\documentclass[10pt]{article}
\usepackage[letterpaper,margin=1in,headheight=13pt,headsep=18pt]{geometry}
\usepackage[T1]{fontenc}
\usepackage[utf8]{inputenc}
\usepackage{mathptmx}
\usepackage{courier}
\usepackage{fancyhdr}
\usepackage{microtype}
\usepackage{amsmath,amssymb,booktabs,graphicx,tabularx,multirow}
\usepackage{xcolor}
\usepackage{caption}
\usepackage{xurl}
\usepackage{flafter}
\usepackage{placeins}

\usepackage[hidelinks]{hyperref}
\newcommand{\papertitle}{Motion Boundary Detection with Pooled Global Context: Early Exit and Continual Learning on CompMo}
\hypersetup{pdftitle={\papertitle},pdfauthor={Andreas Hirnsperger and Bertram Taetz}}
\usepackage[capitalize,noabbrev]{cleveref}
\usepackage{enumitem}
\renewcommand{\arraystretch}{1.13}
\AtBeginDocument{%
  \setlength{\abovedisplayskip}{8pt plus 2pt minus 2pt}%
  \setlength{\belowdisplayskip}{8pt plus 2pt minus 2pt}%
  \setlength{\abovedisplayshortskip}{6pt plus 2pt minus 1pt}%
  \setlength{\belowdisplayshortskip}{6pt plus 2pt minus 1pt}}
\setlist{nosep,leftmargin=*}
\newcommand{\tahrm}{TA-HRM}
\newcommand{\actq}{ACT-Q}
\newcommand{\acte}{ACT-E}
\newcommand{\meanstd}[2]{#1\,$\pm$\,#2}

\makeatletter
\renewcommand{\section}{%
  \@startsection{section}{1}{0pt}%
  {-2.5ex plus -0.5ex minus -0.2ex}%
  {1.2ex plus 0.2ex}%
  {\normalfont\large\bfseries}}

\renewcommand{\subsection}{%
  \@startsection{subsection}{2}{0pt}%
  {-2ex plus -0.5ex minus -0.2ex}%
  {0.8ex plus 0.2ex}%
  {\normalfont\normalsize\bfseries}}
\makeatother
\renewenvironment{abstract}{\begin{list}{}{\setlength{\leftmargin}{0.35in}\setlength{\rightmargin}{0.35in}}\item[]\begin{center}\large\textsc{Abstract}\end{center}\vspace{2pt}\normalsize}{\end{list}\vspace{0pt}}
\title{\papertitle}
\author{Andreas Hirnsperger \and Bertram Taetz}
\date{}

\begin{document}
\begin{center}
\vspace*{10pt}
{\fontsize{17}{21}\selectfont\bfseries
Motion Boundary Detection with Pooled Global Context:\\[2pt]
Early Exit and Continual Learning on CompMo\par}
\vspace{22pt}
{\normalsize
\textbf{Andreas Hirnsperger}\textsuperscript{1,2,*}
\qquad
\textbf{Bertram Taetz}\textsuperscript{1,*}
\par}
\vspace{10pt}
{\normalsize
\textsuperscript{1}IT \& Engineering,
IU International University of Applied Sciences,\\
Erfurt, Germany\\[5pt]
\textsuperscript{2}Wiener Neustadt University of Applied Sciences, Austria
\par}
\vspace{8pt}
{\normalsize
\href{mailto:andreas.hirnsperger@hwn.ac.at}{\texttt{andreas.hirnsperger@hwn.ac.at}}\\[2pt]
\texttt{bertram.taetz@iu.org}
\par}
\end{center}
\begingroup
\renewcommand{\thefootnote}{\fnsymbol{footnote}}
\footnotetext[1]{These authors contributed equally to this work.}
\endgroup
\setcounter{footnote}{0}
\vspace{0pt}

\begin{abstract}
We study TA-HRM, a fast--slow architecture with pooled global attention for detecting semantic boundaries in 3D motion. On CompMo, a fixed one-cycle exit was fastest on the same multidepth-supervised backbone and nearly matched the best deployable test F1@5 in both full-sequence and final-stage continual evaluation. Neither the learned halt--continue head nor a confidence rule showed a clear F1 gain over one cycle in paired test-sequence resampling. With frozen weights and the same decoder, overlapping attention windows improved the local Transformer from 0.8096 to 0.8162 IID F1@5 and raised recall near the original window edges, at about 31\% higher forward latency. In shared-output domain-incremental evaluation, the window midpoint alone achieved 0.400 macro-F1@5, highlighting a positional prior in the annotation-defined task.
\end{abstract}

\section{Introduction}
Temporal boundaries partition complex 3D motion into semantically meaningful actions. Their localization supports action segmentation, dense motion captioning, and motion retrieval, but transitions need not coincide with abrupt kinematic changes. A detector must therefore combine local evidence with context extending beyond the immediate transition. CompMo provides 60,000 annotated complex motion sequences with up to ten actions per sequence \cite{xu2025}, enabling localization to be evaluated independently of caption generation.

Transformers implement direct temporal interactions through attention \cite{vaswani2017}, whereas recurrent architectures reuse a state transition over successive updates. The Hierarchical Reasoning Model (HRM) couples fast and slow latent modules to increase computational depth with shared parameters \cite{wang2025}. Its original discrete-reasoning tasks do not establish whether such processing is useful for dense temporal localization, or whether additional inference cycles are necessary once intermediate outputs have been supervised.

We investigate these issues through three linked evaluations: IID localization, representation stability under continual learning (CL) over semantic motion partitions, and the quality--cost relationship of fixed and learned exits. IID evaluation detects all annotated boundaries in complete sequences; CL evaluation instead localizes a designated boundary within an annotation-defined region of a boundary-centered window. The proposed Temporally Aware Hierarchical Reasoning Model (TA-HRM) combines local fast-state processing with unrestricted attention over a temporally pooled slow state. A learned halt/continue controller selects among intermediate outputs without changing the trained boundary backbone. We compare these systems with a local-attention Transformer under a common input and evaluation pipeline.

Our contributions are:
\begin{enumerate}
  \item A fast--slow motion-boundary architecture with pooled global attention and a frozen-backbone comparison of fixed, learned, confidence-based, and reference-informed exits.
  \item Separate full-sequence IID and shared-output domain-incremental evaluations, with a geometry-only center prior and an audit of dataset provenance and localization.
  \item A Transformer window-layout ablation without retraining and paired test-sequence uncertainty estimates that distinguish evaluation noise from variability across training runs.
\end{enumerate}
This is an empirical system comparison rather than a component ablation. All models predict boundaries, not action labels or captions, and receive no task identity. The sequential experiment measures behavior without a dedicated forgetting-mitigation mechanism. The resulting claims concern the specified dataset, task construction, and inference workload.

\section{Related Work}
\paragraph{Motion boundaries.}
Temporal boundaries are studied in generic video event segmentation \cite{shou2021} and in skeleton-based action segmentation, where spatial joint structure and long-range temporal dynamics are both important \cite{filtjens2022}. Motion resources such as BABEL provide frame-aligned actions, overlaps, and explicit transitions \cite{punnakkal2021}, while HumanML3D broadens text--motion coverage \cite{guo2022}. Dense Motion Captioning requires both temporal localization and natural-language description of multiple actions within longer sequences \cite{xu2025}. CompMo was introduced to address the lack of richly segmented complex motions. Our work isolates its localization component: all models predict transition probabilities between adjacent frames, not captions.

\paragraph{Temporal segmentation and localization.}
MS-TCN refines framewise action labels with multistage temporal convolutions \cite{mstcn2019}; ASFormer uses local connectivity and attention-based refinement for action segmentation \cite{asformer2021}. ActionFormer combines multiscale features and local self-attention to localize and classify action intervals \cite{actionformer2022}. These systems illustrate alternatives for organizing temporal context, but their action-label or interval objectives and benchmarks are not direct comparisons with class-agnostic boundary scoring on CompMo.

\paragraph{Recurrent and adaptive computation.}
Universal Transformers recur over depth with shared transformations \cite{universal2019}; Depth-Adaptive Transformer instead exits at different layers \cite{elbayad2020}. CALM uses confidence to allocate depth during language generation \cite{calm2022}. Our confidence reference makes one decision per motion input using a boundary probability, rather than a per-token language-model criterion.
HRM uses coupled modules operating at different update rates \cite{wang2025}. We retain the fast--slow principle but replace discrete reasoning outputs with a dense temporal head and add motion-specific feature extraction. Adaptive Computation Time (ACT) allows input-dependent recurrent updates \cite{graves2016}. Early-exit networks and learned halting distributions offer related but distinct mechanisms \cite{branchynet2016,banino2021}. Our ACT-inspired halt--continue head selects among complete TA-HRM cycles and is trained with supervised cross-entropy on oracle actions.

Independent analysis by the ARC Prize team emphasizes that refinement during training and data augmentation, rather than the hierarchical module structure alone, drive substantial parts of HRM's ARC-AGI performance \cite{arc2025}. Tiny Recursive Model (TRM) explores a simpler recursive architecture \cite{trm2025}. These results motivate caution about attributing gains to hierarchy or depth. They concern discrete reasoning benchmarks, however, and do not establish the contribution of pooled global context in motion-boundary detection.

\paragraph{Continual learning.}
Sequential optimization can overwrite earlier representations, producing catastrophic interference \cite{mccloskey1989,parisi2019}. Continual-learning surveys organize the field around stability--plasticity, transfer, and resource constraints \cite{delange2021,wang2024survey}; domain-specific benchmarks show that these concerns also apply to human-activity signals \cite{jha2021}. Continual-learning work distinguishes task-, domain-, and class-incremental settings \cite{vandeven2022}. Forgetting, backward transfer (BWT), and forward transfer (FWT) summarize different aspects of a full performance matrix \cite{lopezpaz2017,diazrodriguez2018}. We deliberately disable replay, regularization, distillation, and model expansion: the goal is to measure untreated architectural behavior, not to propose a new mitigation algorithm.

Architecture can change the stability--plasticity trade-off in continual learning \cite{mirzadeh2022}; this motivates architecture controls rather than attributing low forgetting in a single trajectory to the recurrence mechanism.

\section{Method}
\subsection{Input representation and boundary targets}
CompMo provides 22-joint 3D skeleton sequences at 20~fps. IID training and all CL splits use up to 512 frames with masked padding. CL windows target a designated boundary. IID validation and testing use full sequences. Let $p_{t,j}\in\mathbb{R}^{3}$ denote joint $j$ at frame $t$, with root index $j_0$. Root-relative positions and masked temporal differences give
\begin{align}
\tilde p_{t,j}&=p_{t,j}-(1-\delta_{j j_0})p_{t,j_0},\nonumber\\
v_t&=\Delta\tilde P_t,\qquad a_t=\Delta v_t,\nonumber\\
x_t&=[\operatorname{vec}(\tilde P_t);\operatorname{vec}(v_t);\operatorname{vec}(a_t)]\in\mathbb{R}^{198}.
\end{align}
Here $\tilde P_t$ collects the joint positions and $\delta$ is the Kronecker delta. The root retains global translation; other joints are root-relative. First- and second-order differences are masked to exclude invalid adjacent frames, including padding. A shared stem projects the 198-dimensional input to width 192, adds sinusoidal positional encoding, and fuses depthwise temporal convolutions of sizes 3, 9, and 21 through pointwise transformations, concatenation, a residual connection, and RMSNorm. For stem output $b_t\in\mathbb{R}^{192}$ and reference transitions $\mathcal{B}$, training uses
\begin{align}
y_t&=\max_{\beta\in\mathcal{B}}\exp\!\left[-\frac{(t-\beta)^2}{2\sigma^2}\right],\quad \sigma=2,\\
p_t&=\operatorname{sigmoid}(z_t),\\
a_t^{\mathrm{f}}&=\alpha y_t+(1-\alpha)(1-y_t),\\
\mathcal{L}_{\mathrm{bd}}&=\frac{\sum_t m_t a_t^{\mathrm{f}}|y_t-p_t|^\gamma\operatorname{BCE}(z_t,y_t)}{\max(1,\sum_t m_t)}.
\end{align}
The logit $z_t$ represents the transition from frame $t$ to $t+1$; $m_t$ excludes invalid transitions. We use $\alpha=0.5$ and $\gamma=2$. BCE is computed directly from logits for numerical stability. The objective applies focal modulation \cite{lin2017} to soft boundary targets; Gaussian supervision and masking are implementation-specific. Since $a_t^{\mathrm f}=0.5$ at this setting, the reduction in the contribution of well-predicted background comes from error modulation rather than unequal class weights. Targets and loss are used for supervision, not for generating inference-time logits.

At inference, local maxima above threshold $\tau$ are decoded with minimum distance $d_{\min}$. Predicted and reference boundaries are matched one-to-one within a tolerance of $k$ frames. We report precision, recall, average precision (AP), and
\begin{equation}
F1@k=\frac{2P_kR_k}{P_k+R_k},
\end{equation}
where $P_k$ and $R_k$ are event precision and recall at tolerance $k$. The primary tolerance is five frames (250~ms); $k\in\{0,1,3,5,10\}$ tests localization sensitivity. AP summarizes the confidence-ranked event candidates rather than framewise classification accuracy.

\subsection{Model families}
\begin{figure}[tp]
\centering
\includegraphics[width=0.73\textwidth]{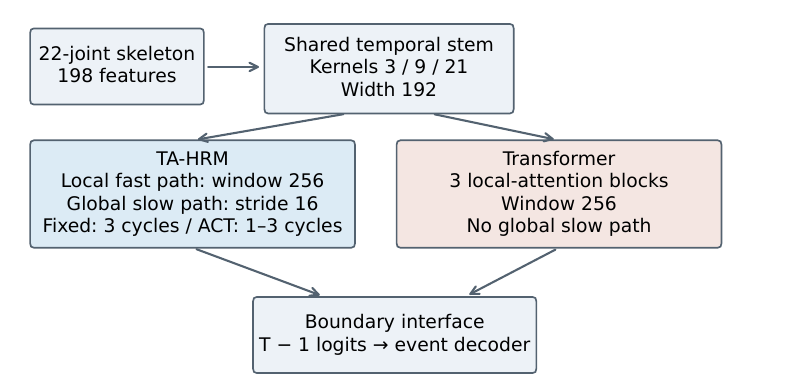}
\caption{Shared input and boundary interface, with different context organization. Both local paths use 256-frame windows. Only TA-HRM has unrestricted attention on pooled slow states, with two low-level updates per high-level cycle. ACT-Q selects one to three cycles; ACT-E uses one cycle in the evaluated runs.}
\label{fig:architecture}
\end{figure}

\Cref{fig:architecture} summarizes the shared input and output pipeline and the model-specific context paths.

\paragraph{Fixed \tahrm.}
The core maintains fast frame-level states $\ell$ and slow states $h$, both of width 192. Let $P$ be masked stride-16 mean pooling, $U$ repeat upsampling, and $\bar b=P(b)$. Write $h^{\uparrow(c-1)}=U(h^{(c-1)})$. For cycle $c\in\{1,2,3\}$ and low-update index $r\in\{0,1\}$, the gate is recomputed from the current low state before each low update:
\begin{align}
g_t^{(c,r)}&=\operatorname{sigmoid}\!\left(W_g[\ell_t^{(c,r)};h_t^{\uparrow(c-1)}]+b_g\right),\\
f^{(c,r)}&=b+\ell^{(c,r)}+g^{(c,r)}\odot h^{\uparrow(c-1)},\\
\ell^{(c,r+1)}&=\mathcal{N}_L\!\left(F_L(f^{(c,r)})\right),\\
h^{(c)}&=\mathcal{N}_H\!\left(F_H(\bar b+h^{(c-1)}+P(\ell^{(c,2)}))\right).
\end{align}
The initial states are $\ell^{(1,0)}=b$ and $h^{(0)}=0$; subsequent cycles carry $\ell^{(c,0)}=\ell^{(c-1,2)}$. The operators $\mathcal N_L$ and $\mathcal N_H$ are outer RMSNorm layers. Shared blocks $F_L,F_H$ contain pre-normalized attention and SwiGLU feed-forward transformations with residual additions \cite{zhang2019,shazeer2020}. All updates respect validity masks. The low block attends within non-overlapping 256-frame windows. The high block attends globally over pooled states: 32 positions for 512 frames, not 512 full-resolution tokens. Upsampling exposes this context to the transition head and subsequent low updates. A transition feature contrasts adjacent states,
\begin{align}
r_t={}&[\ell_t;\ell_{t+1};h_t^\uparrow;h_{t+1}^\uparrow;|\Delta\ell_t|;\nonumber\\
&|\Delta h_t^\uparrow|;|\Delta b_t|;1-\cos(h_t^\uparrow,h_{t+1}^\uparrow)],\\
z_t={}&\operatorname{BoundaryHead}\!\left(\operatorname{TransitionExtractor}(r_t)\right).
\end{align}
The transition extractor maps the raw $7d+1$ features to width $d=192$ using a linear projection, GELU, dropout, and LayerNorm, followed by validity masking. The boundary head applies a separate linear layer, GELU, dropout, and a final scalar projection. The head produces $T-1$ logits from $T$ frames. Fixed \tahrm{} has 1,823,041 parameters. Training supervises intermediate depths with a separate optimizer update per segment, carrying detached recurrent states forward \cite{lee2015,wang2025}. Within a segment, preliminary refinements run without autograd; only the final low/high update is differentiated. Both training and inference use the same sequential forward-update structure, recomputing the feedback gate before each low update. During backbone training, gradients are stopped through the preliminary refinement and carried recurrent states. This one-step gradient approximation does not solve an implicit deep-equilibrium model \cite{bai2019} or assume convergence of the recurrent states.

\paragraph{\tahrm-ACT.}
The ACT variant may stop after one, two, or three high-level cycles. A linear $192\rightarrow2$ halt--continue head maps the pooled high-level state to two logits, one per action. It adds 386 parameters, for 1,823,427 total. We train the boundary backbone first, then freeze it and train only the head. For IID evaluation, ACT reuses the fixed-\tahrm{} backbone of the same seed. In continual learning, ACT follows its own sequential backbone trajectory before each head-training stage.

For sequence $n$, the halt--continue head reads a masked temporal mean $\bar h_n^{(c)}$ of the slow state. Stop-gradient, denoted $\operatorname{sg}$, isolates the head from the boundary representation. The two logits $q_n^{(c)}$ define action probabilities $\pi_n^{(c)}$; an oracle uses the balanced boundary losses at all three depths:
\begin{align}
q_n^{(c)}&=W_Q\operatorname{sg}(\bar h_n^{(c)})+b_Q,\quad\pi_n^{(c)}=\operatorname{softmax}(q_n^{(c)}),\\
J_{n,c}&=\ell_{n,c}^{\mathrm{bal}}+\lambda\max(\ell_{n,1}^{\mathrm{bal}},10^{-6})(c-1),\\
c_n^*&=\arg\min_{c\in\{1,2,3\}}J_{n,c},\quad a_{n,c}^*=\begin{cases}\mathrm{continue},&c<c_n^*,\\\mathrm{halt},&c=c_n^*,\end{cases}\\
\mathcal L_Q^{(c)}
&=
\begin{cases}
-\dfrac{1}{|\Omega_c|}
 \displaystyle\sum_{n\in\Omega_c}\log\pi_{n,a^*_{n,c}}^{(c)},
 & |\Omega_c|>0,\\[4pt]
0, & |\Omega_c|=0.
\end{cases}
\end{align}
Here $\lambda=0.01$ and $\Omega_c=\{n:c\le c_n^*\}$ is the set of supervised sequences at cycle $c$ in the current training batch. The controller loss is computed separately at each cycle, with a separate optimizer step rather than a single update on a cross-cycle average. The oracle loss $\ell_{n,c}^{\mathrm{bal}}$ equally weights mean losses over boundary neighborhoods ($y_t\ge0.10$) and background when both exist, otherwise using the nonempty group. This balancing is specific to the oracle. The oracle uses reference targets during training; inference uses only the learned probabilities:
\begin{equation}
d_{\tau_h}(x_n)=\min\!\left(\{c:\pi_{n,\mathrm{halt}}^{(c)}>\tau_h\}\cup\{3\}\right).
\end{equation}
We retain two validation-selected policies. \actq{} maximizes boundary quality. \acte{} minimizes mean cycles among policies no more than 0.01 absolute F1 below the best validation policy,
\begin{align}
\pi_E&=\arg\min_{\pi\in\Pi}\bar c(\pi)\quad\text{s.t.}\nonumber\\
F1@5(\pi)&\ge \max_{\pi'\in\Pi}F1@5(\pi')-0.01.
\end{align}
When training only the halt--continue head, the boundary-loss weight is $\lambda_{\mathrm B}=0$ and the controller-loss weight is $\lambda_{\mathrm Q}=0.1$; the halt threshold $\tau_h$ is selected on validation data, not learned. The backbone is in evaluation mode and remains frozen. Both policies share weights but may use different decoder and halt thresholds. In the reported runs, ACT-E always exits after one cycle. Its savings therefore characterize a fixed early-exit operating point.

\paragraph{Transition Transformer.}
The controlled non-hierarchical baseline replaces the recurrent core with three local self-attention/SwiGLU blocks. For attention window $w=256$,
\begin{equation}
\operatorname{Attn}(Q,K,V)=\operatorname{softmax}\!\left(\frac{QK^\top}{\sqrt{d_h}}+A_w\right)V,
\end{equation}
where $(A_w)_{ij}=0$ within the same valid local window and $-\infty$ otherwise. The model uses six heads, feed-forward width 768, dropout 0.1, and 2,341,441 parameters. Input features, stem dimension, boundary loss, decoder search, and nominal epoch budget are shared with the recurrent models. Local windows are shared with TA-HRM's fast path, but the Transformer has no separate global slow path. The shared stem and transition transformations permit limited cross-window communication. The frozen window-layout diagnostic changes attention partitions at inference only; neither a global-path Transformer nor independent Transformer tuning was evaluated. Equal epoch budgets do not imply equal training compute.

\begin{table}[t]
\centering
\caption{Model and training configuration.}
\label{tab:config}
\normalsize
\begin{tabularx}{\columnwidth}{@{}lX@{}}
\toprule
Item & Configuration \\
\midrule
Input & 20 fps; 22 joints $\times$ 3; training crops of up to 512 frames \\
Features & root-relative position, velocity, acceleration \\
Shared width & $d=192$; 6 attention heads; FFN 768 \\
Fixed \tahrm & 3 high cycles; 2 low steps; stride 16 \\
\tahrm-ACT & 1--3 cycles; frozen backbone; $192\rightarrow2$ halt--continue head \\
Transformer & 3 blocks; local attention window 256 \\
Optimization & AdamW \cite{adamw2019}, $2\cdot10^{-4}$, weight decay 0.01 \\
Gradient clipping & global norm: 0.25 for Fixed \tahrm{} and Transformer; 1.0 for ACT, including its CL backbone training \\
Schedule & 5\% warm-up, cosine decay, automatic mixed precision (AMP) \\
Training & batch 4; max. 20 epochs; patience 5 \\
Seeds & 42, 123, 456 \\
\bottomrule
\end{tabularx}
\end{table}

\subsection{IID protocol}
\Cref{tab:config} summarizes the architecture and training settings.
For every seed, models use 20,000 training and 2,500 validation sequences. IID training uses crops of at most 512 frames, whereas validation for checkpoint selection and decoder calibration and final IID testing use uncropped sequences. The best checkpoint is selected by validation F1@5 using a common working decoder ($\tau=0.45$, $d_{\min}=30$). The final decoder (and, for ACT, halt threshold) is calibrated on validation before testing on 6,000 sequences per model-policy and seed. See \cref{app:repro} for the selection grid and provenance.

Across the complete 60,000-sequence CompMo release, the median sequence length is 782 frames and the 95th percentile is 1,408 frames. For the 6,000-sequence IID test split, the corresponding values are 788 and 1,420 frames. These statistics describe the original sequence lengths before training-time cropping.

\subsection{Semantically partitioned CL protocol}
We form four semantic tasks according to the action beginning immediately after a boundary: (1) Locomotion \& Navigation, (2) Posture \& Balance, (3) Object Interaction, and (4) Sports, Gesture \& Exercise. Deterministic prefix and gap rules assign captions; ambiguous cases are excluded, and sequences are disjoint across tasks. Each task has 5,000 training and 625 validation windows. Test counts are 1,873, 1,357, 683, and 1,873, respectively. We preserve all 5,786 eligible test windows and report an equal macro-average over tasks, so each task contributes 25\% despite unequal sample counts.

Models are optimized naively in the fixed order above without replay or other mitigation. We store an untrained stage-0 model and a checkpoint after each task. Policies are selected using final-stage validation data for each model and seed. For TA-HRM-ACT, we retain both ACT-Q and ACT-E. Each selected policy is applied unchanged to all cells of its corresponding test trajectory. The resulting metrics are therefore conditional on a retrospective validation policy rather than an online policy available at each historical stage. The locked test evaluation contains 5 stages $\times$ 4 tasks $\times$ 12 model-policy/seed combinations = 240 cells and 347,160 stored sequence predictions.

This is a domain-incremental protocol over semantic partitions with a shared boundary output. Task phases are known to the runner, but task IDs neither enter the network nor select output heads. Each CL instance is cropped around a designated boundary, subject to sequence limits; neighboring transitions can remain visible. The CL evaluation uses the designated target and its mask rather than all boundaries in the sequence. Consequently, IID and CL F1 values are not directly comparable.

Reference annotations determine both the CL input window and the search region for the decoder. The decoder searches only within the target boundary's temporal cell, delimited by the midpoints to neighboring reference boundaries, or by the sequence limits when a neighbor is absent. Other transitions may remain visible as input context but are not evaluation targets. The CL test therefore measures boundary localization within an annotation-defined region rather than unrestricted detection across the full sequence.

Let $R_{i,j}$ denote F1@5 on task $j$ after training through task $i$, with $K=4$ tasks. Define the best observed post-learning score $M_j=\max_{j\le i\le K}R_{i,j}$. We compute
\begin{align}
\mathrm{Final}&=\frac{1}{K}\sum_{j=1}^K R_{K,j},\\
\mathrm{Forget}&=\frac{1}{K-1}\sum_{j=1}^{K-1}\max(0,M_j-R_{K,j}),\\
\mathrm{BWT}&=\frac{1}{K-1}\sum_{j=1}^{K-1}(R_{K,j}-R_{j,j}),\\
\mathrm{FWT}&=\frac{1}{K-1}\sum_{j=2}^{K}(R_{j-1,j}-R_{0,j}).
\end{align}
FWT is reported for protocol completeness but interpreted descriptively because it depends strongly on random stage-0 performance and task similarity.

\subsection{Compute profiling and statistics}
The original RTX~4090 profiles use a fixed validation batch of four 512-frame inputs; the supplementary early-exit and window profiles use the workloads stated in their respective captions. Times exclude data loading, transfer, event decoding, and serialization. Profiler-estimated FLOPs cover supported operators only. Seed means and sample SDs are descriptive.

We also report marginal paired 95\% percentile bootstrap intervals from 20,000 sequence resamples. Within each draw the same sequences are used for all compared policies and seeds. In CL we resample separately within each task, keeping windows from a sequence together, then give tasks equal weight. We recompute the metrics and contrast within each draw and average seeds equally. These intervals describe test-set sampling uncertainty conditional on the three fitted seeds; they do not capture training variability, adjust for multiple comparisons, or establish equivalence.

\section{Results}
\subsection{IID boundary detection}
\begin{figure}[!htbp]
\centering
\begin{minipage}[c]{0.64\textwidth}
\centering
\includegraphics[width=0.90\linewidth]{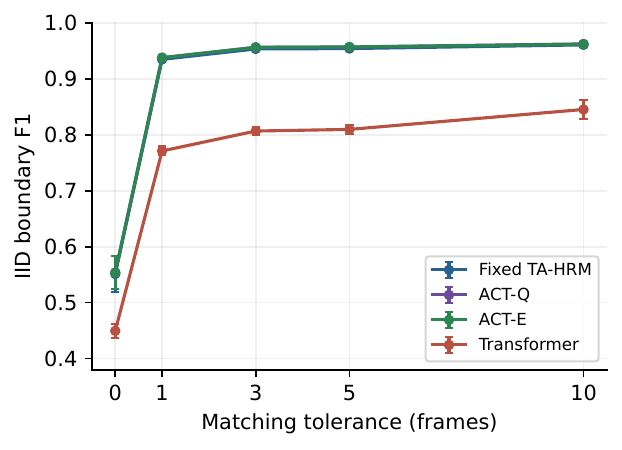}
\end{minipage}\hfill
\begin{minipage}[c]{0.33\textwidth}
\centering
\includegraphics[width=0.90\linewidth]{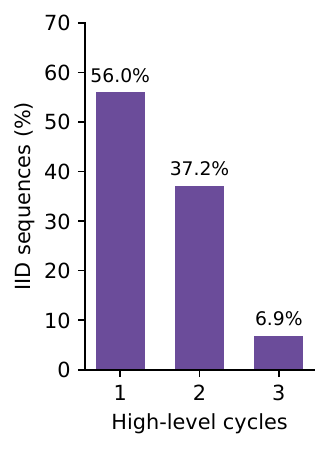}
\end{minipage}
\caption{IID results. Left: boundary quality across matching tolerances with sample-SD error bars. Right: allocation of high-level cycles; fixed \tahrm{} always uses three cycles and \acte{} always uses one.}
\label{fig:iidtol}
\end{figure}

\Cref{tab:iid} shows higher IID F1@5 for the evaluated TA-HRM policies than for the implemented Transformer. \actq{} exceeds the separately trained Fixed \tahrm{} by 0.00288 (paired 95\% CI [0.00232, 0.00344]). This cross-backbone comparison does not isolate the controller. The difference between \actq{} and a fixed one-cycle exit on the same backbone is examined below. The family separation persists across temporal tolerances (\cref{fig:iidtol}).

\begin{table}[!htbp]
\centering
\caption{Locked IID test results (mean $\pm$ sample SD over three seeds). F1 and AP use five-frame event tolerance; parameters are in millions.}
\label{tab:iid}
\setlength{\tabcolsep}{2.8pt}
\begin{tabular}{@{}lccc@{}}
\toprule
Model/policy & F1@5 & AP@5 & Params \\
\midrule
Fixed \tahrm & 0.9541$\pm$0.0029 & 0.9474$\pm$0.0027 & 1.823M \\
\actq & 0.9570$\pm$0.0019 & 0.9496$\pm$0.0012 & 1.823M \\
\acte & 0.9569$\pm$0.0017 & 0.9461$\pm$0.0044 & 1.823M \\
Transformer & 0.8096$\pm$0.0085 & 0.7472$\pm$0.0206 & 2.341M \\
\bottomrule
\end{tabular}
\end{table}

The quality-oriented ACT policy assigns 55.97\% of IID test sequences to one, 37.17\% to two, and 6.86\% to three cycles (sequence-weighted mean 1.509; \cref{fig:iidtol}). The seed-policy mean measured in compute profiling is \meanstd{1.58}{0.52}; the two summaries use different aggregation units and are not interchangeable.

\subsection{Semantically partitioned CL}
\begin{figure}[!htb]
\centering
\includegraphics[width=0.90\textwidth]{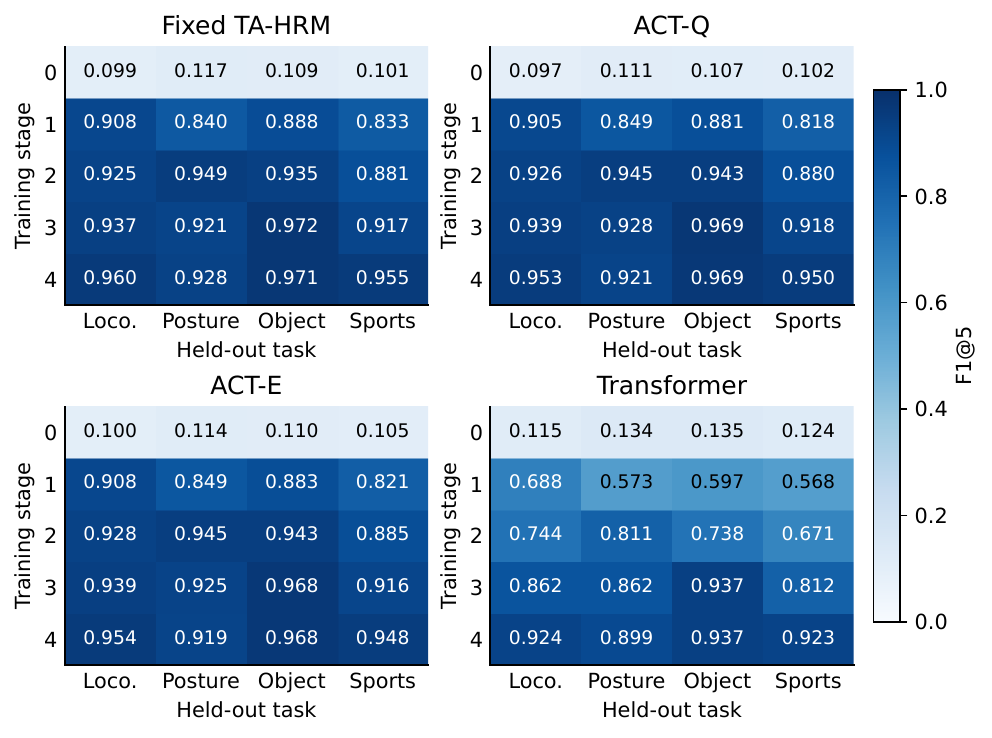}
\caption{Complete continual F1@5 matrices, averaged over three seeds. Rows are the untrained state (0) and post-task stages (1--4); columns are held-out semantic tasks. Shared final-stage validation policies are fixed across all cells. Read these matrices together with the metrics in Table~\ref{tab:cl}.}
\label{fig:cl}
\end{figure}

Fixed \tahrm{} has the highest observed final macro-F1@5 (\meanstd{0.9536}{0.0060}). Fixed minus \actq{} is 0.00550 (paired 95\% CI [0.00236, 0.00861]) and Fixed minus \acte{} is 0.00655 ([0.00334, 0.00979]); these policies use separately trained backbones from Fixed \tahrm{} (\cref{tab:cl,fig:cl}). Low forgetting and positive BWT describe this trajectory, not architecture-specific resistance to forgetting. The Transformer's small forgetting is accompanied by a weaker early diagonal and lower final quality.

A geometry-only reference predicts one transition at the integer midpoint of each unpadded window, without motion features, task identity, or access to the decoder's annotation-defined cell. Its final macro-F1@5 is 0.4000 (95\% CI [0.3865, 0.4137]); the four trained policies achieve 0.9209--0.9536 on the same windows. Paired improvements range from 0.5210 for the Transformer ([0.5063, 0.5353]) to 0.5536 for Fixed \tahrm{} ([0.5393, 0.5676]). This measures the positional prior from window construction, not the causal contribution of the decoder mask or the source of BWT.

\begin{table}[!htbp]
\centering
\caption{Locked shared-output CL results (mean $\pm$ sample SD over three seeds). Final F1 is an equal macro-average over four tasks. Final cycles are measured on CL test instances, not on the profiling batch.}
\label{tab:cl}
\small
\setlength{\tabcolsep}{3pt}
\renewcommand{\arraystretch}{1.25}
\begin{tabular*}{\textwidth}{@{\extracolsep{\fill}}lccccc@{}}
\toprule
Model/policy & Final F1@5 & Avg. forgetting & BWT & FWT$^{\dagger}$ & Final cycles \\
\midrule
Fixed \tahrm & 0.9536$\pm$0.0060 & 0.0072$\pm$0.0031 & 0.0104$\pm$0.0090 & 0.7879$\pm$0.0607 & 3.00$\pm$0.00 \\
\actq & 0.9481$\pm$0.0056 & 0.0085$\pm$0.0028 & 0.0075$\pm$0.0051 & 0.7967$\pm$0.0522 & 2.14$\pm$1.02 \\
\acte & 0.9470$\pm$0.0048 & 0.0092$\pm$0.0021 & 0.0065$\pm$0.0035 & 0.7929$\pm$0.0505 & 1.00$\pm$0.00 \\
Transformer & 0.9209$\pm$0.0200 & 0.0013$\pm$0.0020 & 0.1083$\pm$0.0189 & 0.5768$\pm$0.0849 & -- \\
\bottomrule
\end{tabular*}
\vspace{1mm}
\parbox{\textwidth}{\footnotesize
$^{\dagger}$ FWT is baseline- and task-dependent and is reported descriptively, not as a primary ranking claim.}
\end{table}

At the final stage, Posture \& Balance is consistently the hardest task, with F1 values of 0.9282, 0.9206, 0.9185, and 0.8994 for fixed \tahrm, \actq, \acte, and Transformer. Object Interaction is the strongest (0.9709, 0.9686, 0.9678, and 0.9373). Equal task weighting prevents the larger Locomotion and Sports test sets from dominating the aggregate.

\FloatBarrier

\subsection{Quality--efficiency trade-off}
\begin{figure}[!htbp]
\centering
\includegraphics[width=\textwidth]{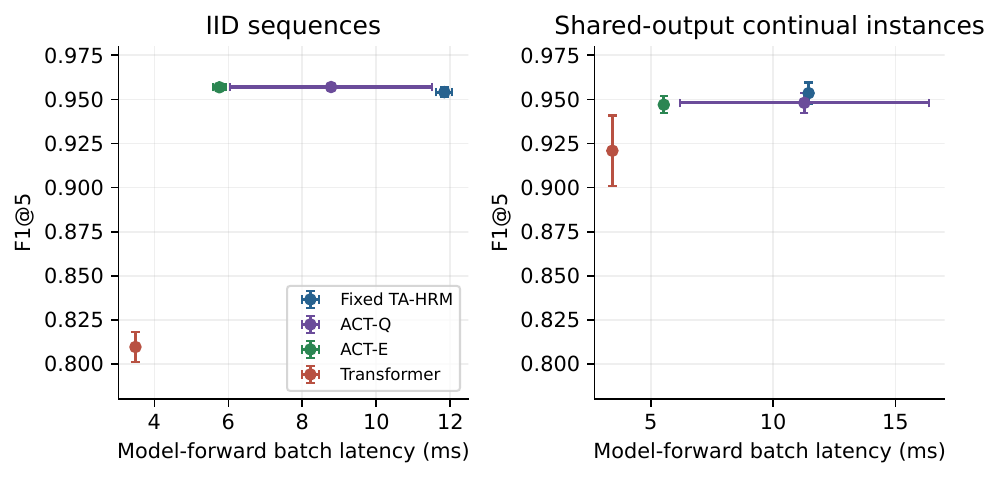}
\caption{Original system-level quality versus model-forward batch latency, including separately trained backbones. Error bars are seed SDs, not confidence intervals. The matched-backbone exit comparison is in \cref{tab:frozenexit}; IID and CL use different evaluation units.}
\label{fig:tradeoff}
\end{figure}

\Cref{tab:compute,fig:tradeoff} reveal distinct quality--cost operating points. The Transformer has the lowest batch latency (3.43--3.49~ms) and lower boundary quality. Fixed \tahrm{} has the largest observed continual-quality mean at deterministic depth. ACT-E reduces CL-profile latency from 11.453 to 5.530~ms and FLOPs from 23.469 to 8.233~GFLOPs: relative savings of 51.7\% and 64.9\%, respectively. Its mean final CL F1 is lower by 0.0066. ACT-Q occupies an intermediate IID operating point but has substantial cross-seed variability in CL profiling. Throughput is averaged per seed rather than obtained by inverting mean latency.

\begin{table}[!htbp]
\centering
\caption{RTX~4090 model-forward profiles over three seeds. Latency and FLOPs are per batch of four 512-frame inputs; throughput is sequences/s. Mean $\pm$ sample SD is shown where it varies. Peak memory is allocated inference memory in MiB.}
\label{tab:compute}
\small
\setlength{\tabcolsep}{3pt}
\begin{tabular*}{\textwidth}{@{\extracolsep{\fill}}llrrrrr@{}}
\toprule
Regime & Policy & Latency (ms) & Sequences/s & GFLOPs & Peak MiB & Cycles \\
\midrule
IID & Fixed & 11.841$\pm$0.218 & 337.9$\pm$6.2 & 23.469 & 70.2 & 3.00 \\
IID & \actq & 8.778$\pm$2.738 & 493.8$\pm$184.1 & 12.680$\pm$3.967 & 78.0$\pm$9.4 & 1.58$\pm$0.52 \\
IID & \acte & 5.758$\pm$0.164 & 695.0$\pm$20.0 & 8.233 & 67.2 & 1.00 \\
IID & Transformer & 3.488$\pm$0.032 & 1146.9$\pm$10.4 & 10.288 & 56.8 & -- \\
\midrule
CL & Fixed & 11.453$\pm$0.099 & 349.3$\pm$3.0 & 23.469 & 70.2 & 3.00 \\
CL & \actq & 11.277$\pm$5.086 & 434.3$\pm$264.8 & 17.761$\pm$8.306 & 85.0$\pm$15.5 & 2.25$\pm$1.09 \\
CL & \acte & 5.530$\pm$0.113 & 723.5$\pm$14.7 & 8.233 & 67.2 & 1.00 \\
CL & Transformer & 3.427$\pm$0.076 & 1167.7$\pm$26.2 & 10.288 & 56.8 & -- \\
\bottomrule
\end{tabular*}
\end{table}

\FloatBarrier
\subsection{Early exit on the same backbone}
We hold the ACT backbone fixed within each seed and regime. Each fixed depth has its own decoder selected on validation. The confidence baseline stops when the maximum valid boundary probability reaches a validation-selected cutoff, or at cycle three. The oracle uses references to pick one of the three fixed outputs for each input so as to maximize pooled micro-F1 (within each CL task before macro-averaging). It is a ceiling for these decoded outputs only, not a deployable policy. The latency runs execute the actual selected depths, rather than computing all three cycles and discarding later outputs.

\begin{table}[!htbp]
\centering
\small
\caption{Frozen ACT backbone on IID and final-stage CL. F1@5 and forward milliseconds per batch are means over three seeds. Latency uses four validation inputs padded to 512 frames on an RTX~4090. The reference-informed oracle has no operational latency.}
\label{tab:frozenexit}
\begin{tabular}{@{}lrrrr@{}}
\toprule
& \multicolumn{2}{c}{IID} & \multicolumn{2}{c}{Final CL}\\
Policy & F1@5 & ms/batch & F1@5 & ms/batch\\
\midrule
Fixed 1 & 0.95688 & 4.60 & 0.94700 & 4.60\\
Fixed 2 & 0.95500 & 8.04 & 0.94837 & 8.07\\
Fixed 3 & 0.95416 & 11.51 & 0.94812 & 11.55\\
\actq & 0.95703 & 8.46 & 0.94806 & 11.45\\
\acte & 0.95688 & 5.60 & 0.94700 & 5.67\\
Confidence & 0.95690 & 7.48 & 0.94805 & 12.81\\
Oracle & 0.96319 & -- & 0.95629 & --\\
\bottomrule
\end{tabular}
\end{table}

As shown in \cref{tab:frozenexit}, one cycle was the fastest measured option and matched \acte{} in both regimes. Relative to one cycle, \actq{} gained 0.00015 on IID and 0.00106 on CL; the confidence rule gained 0.00002 and 0.00105. All four paired intervals include zero (\cref{tab:exitci}). The oracle gains of 0.00632 and 0.00928 show some room for better depth selection, but neither tested adaptive rule demonstrates a clear gain. This is evidence for inexpensive early inference from a multidepth-supervised backbone, not evidence that a learned input-dependent controller is necessary or that one-cycle training would suffice.

\subsection{Exploratory analysis of attention-window edges}
After the locked primary evaluation, we analyzed saved IID predictions without changing checkpoints, decoder calibration, or training. This secondary analysis was not a pre-specified confirmatory test. For a zero-based transition index $b$ between frames $b$ and $b+1$, distance to a 256-frame window edge is
\begin{align}
u(b)&=(b+1)\bmod256,\nonumber\\
d(b)&=\min\{u(b),\,256-u(b)\}.
\end{align}
The transition between frames 255 and 256 therefore has distance zero. The same global one-to-one matching as in the primary evaluation is performed before reference targets are stratified; predictions are not rematched within bins. Counts reconstruct the original true-positive (TP), false-positive (FP), and false-negative (FN) totals. The periodic distance also includes positions near the start/end of the frame grid, so the bins should not be interpreted as an isolated intervention on internal window boundaries.

\begin{figure}[!htbp]
\centering
\includegraphics[width=0.45\linewidth]{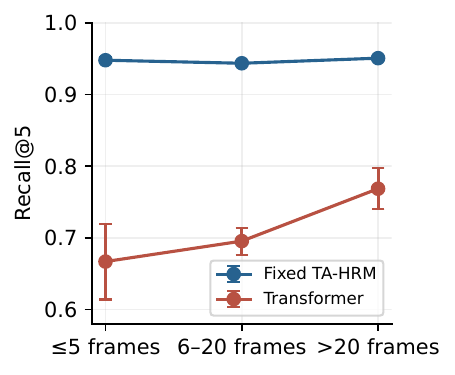}
\caption{Exploratory periodic-edge stratification of unchanged IID predictions. Error bars show sample SD across three seeds. The frozen window-layout diagnostic in \cref{tab:windowtest} uses only internal reference edges and does not reuse this figure as an intervention result.}
\label{fig:edge}
\end{figure}

\begin{table}[!htbp]
\centering\normalsize
\caption{Exploratory IID recall@5 by reference-target distance. Counts are identical across seeds; values are mean $\pm$ sample SD.}
\label{tab:edge}
\begin{tabular}{@{}lrrr@{}}
\toprule
Distance & Targets & Transformer & Fixed\\
\midrule
$d\le5$ & 999 & 0.6670$\pm$0.0530 & 0.9479$\pm$0.0044 \\
$6\le d\le20$ & 3,025 & 0.6955$\pm$0.0188 & 0.9437$\pm$0.0016 \\
$d>20$ & 25,990 & 0.7687$\pm$0.0289 & 0.9508$\pm$0.0037 \\
\bottomrule
\end{tabular}
\end{table}
The Transformer shows lower recall near edges, whereas fixed TA-HRM does not show a comparably pronounced decrease (\cref{tab:edge,fig:edge}). Of 30,014 targets, only 4,024 are within 20 frames of an edge. Assigning all these Transformer targets its observed interior recall would increase overall recall from 0.7579 to 0.7687, an absolute increase of 0.0108. Relative to the 0.1921 fixed-minus-Transformer recall gap, this amounts to 5.6\%. This is a descriptive replacement calculation, not a causal decomposition or an estimate of F1 improvement; it does not model false positives or changes induced by a different architecture.

\subsection{Transformer window-layout comparison without retraining}
On the three original IID checkpoints, we compare the original 256-frame grid, a shift of 128 frames in all three attention blocks, an alternating $0/128/0$ grid, and within-block overlap (256-frame windows at stride 128). Overlap averages valid attention outputs for each frame before the residual and feed-forward sublayer. There is no wraparound or change to weights, input positions, or model training. The original grid exactly reproduces the retained test predictions. The primary comparison holds each seed's original decoder fixed; a sensitivity analysis recalibrates each variant on validation only. All variants use the same reference bins, measured from the nearest \emph{internal} edge of the original grid.

\begin{table}[!htbp]
\centering
\small
\caption{Transformer window-layout comparison with fixed model weights and the original decoder. Edge recall is recall@5 for the 999 references within five frames of an original internal edge. Batch times are means of the seed medians on the same full-length validation batches of four.}
\label{tab:windowtest}
\begin{tabular}{@{}lrrr@{}}
\toprule
Grid & IID F1@5 & Edge recall & ms/batch\\
\midrule
Original & 0.80964 & 0.66700 & 3.82\\
Shifted & 0.79213 & 0.69403 & 3.98\\
Alternating & 0.76907 & 0.67768 & 3.87\\
Overlapping & 0.81620 & 0.70537 & 4.99\\
\bottomrule
\end{tabular}
\end{table}

As shown in \cref{tab:windowtest}, overlap improved F1@5 by 0.00656 (paired 95\% CI [0.00516, 0.00797]) and recall at the original edges by 3.84 percentage points ([2.64, 5.05]). Recall also improved away from the edges (above 20 frames: +1.58 points [1.41, 1.75]). With variant-specific validation calibration, the improvements persisted: +0.00800 F1@5 ([0.00663, 0.00941]) and +1.97 points at the edges ([0.79, 3.15]). Shifting increased recall at old edges with a fixed decoder but reduced overall F1; its edge gain disappeared after recalibration. Alternating reduced overall F1 under both decoders. Overlap raised forward time by about 31\%; the comparison is not compute-matched.

\subsection{CompMo validity checks}
CompMo's released train, validation, and test splits are disjoint at the level of complete sequences. However, source clips can be reused in different CompMo sequences: the timeline metadata show overlapping source-clip IDs between each pair of splits. We used the released sequences without reassembling clips. Grouping mirror variants, released train and test share 2,477 identifiable source IDs. In our evaluation, 5,033 of 6,000 IID test sequences and 4,889 of 5,786 CL test windows belong to sequences with an identifiable source also used in training. The effect on scores was not measured.

Of 24,014 consecutive IID reference pairs, 373 (in 353 sequences) are strictly less than 30 frames apart. In CL, 122 of 5,786 targets have such a neighbor inside the crop, but the neighbor is not a second target for the cell-restricted decoder. These counts indicate possible competition at the 30-frame working distance, not a hard recall bound: final decoders can use shorter distances and matching allows $\pm5$ frames. For matched IID detections the median signed offset is zero for all policies; the central 90\% runs from $-1$ to $+1$ frame, and mean absolute offsets range from 0.44 to 0.51 frames. Missed targets and false alarms are not included in the offset distribution.

\begin{figure}[!htbp]
\centering
\includegraphics[width=0.93\linewidth]{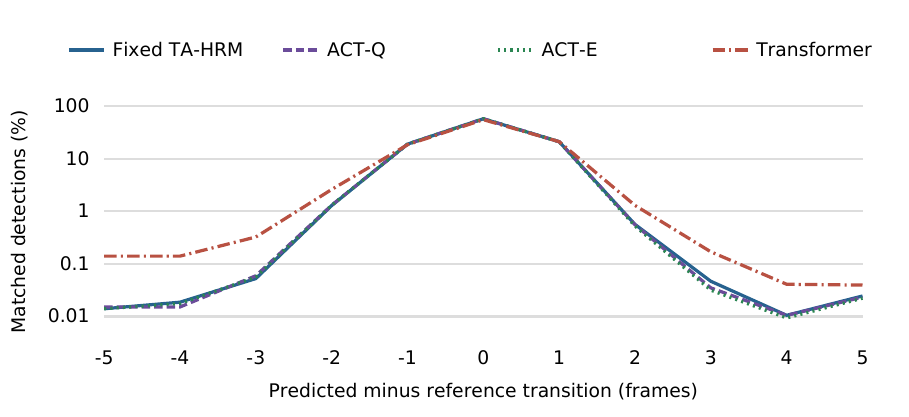}
\caption{Signed temporal offsets for matched IID detections, pooled over three seeds and normalized within policy. Negative values are early predictions. The vertical axis is logarithmic so rare offsets remain visible; unmatched predictions and references are excluded.}
\label{fig:offsets}
\end{figure}

The offset plot in \cref{fig:offsets} reports the full signed distribution among matches. As an exploratory stitching probe, we compare root displacement and root-relative joint second differences at annotated boundaries with nearby nonboundary controls on the same sequence. In 30,004 eligible IID comparisons the boundary measure exceeds its paired control in 33.8\% and 37.2\%, respectively. Neither measure shows systematically larger jumps at boundaries; lower local motion may itself be informative. The probe does not distinguish an assembly cue from a genuine action transition or establish what the detector uses.

\FloatBarrier
\section{Discussion}
\subsection{Architecture comparison}

Overlapping windows improve the local Transformer, particularly near the original window edges. After validation recalibration, it reaches 0.8176 IID F1@5, compared with 0.9541 for Fixed \tahrm{}. Both systems use 256-frame local attention; TA-HRM additionally exchanges information across windows through its pooled global path. These implementations also differ in recurrence, weight sharing, and depth supervision. The original profiles estimate 10.3 versus 23.5 GFLOPs per batch, respectively. Matching context and compute and tuning each model separately would help isolate the contribution of recurrence.

The baseline is a controlled implementation reference, not a separately tuned state-of-the-art system. Shared width, preprocessing, and decoder search control parts of the pipeline, but parameter counts, context, and optimization opportunities remain different. In CL, Fixed \tahrm{} and TA-HRM-ACT also use separately trained backbones with different gradient-clipping thresholds (0.25 and 1.0, respectively). Their final-quality difference therefore combines backbone-training and inference-policy differences rather than isolating an early-exit effect. Temporal convolutional networks (TCNs) \cite{lea2017}, bidirectional gated recurrent units (BiGRUs), and global-attention Transformers would provide additional baselines. Published CompMo captioning scores are not directly comparable because they jointly assess localization and language generation. The observed gap therefore supports a comparison of these implemented systems, not a general ranking of recurrent and attention-based architectures.

\subsection{Early exit and depth supervision}
One cycle offered the best measured latency and nearly preserved F1 on the same multidepth-supervised backbone. The paired intervals describe the differences without establishing formal equivalence. Training a matched single-cycle model would test the contribution of multidepth supervision. ACT searches more operating points than a fixed policy, and its CL latency varies across seeds.

\subsection{Stability under semantic partitioning}
All four tasks share the same skeleton features and boundary output. TA-HRM FWT near 0.79 measures improvement on not-yet-trained partitions relative to the untrained model under the same final-stage validation-selected policy. Its magnitude depends on the low stage-0 baseline and shared task structure; it is not an isolated estimate of a continual-learning mechanism's transfer benefit. The shared feature and output spaces are compatible with limited interference, so small forgetting is not unexpected. The result is stability under this task construction, not general resistance to catastrophic forgetting. Positive BWT and a high final score must be interpreted jointly with the diagonal and stage-zero baselines. The Transformer's 0.0013 forgetting and 0.1083 BWT partly reflect improvement from a weaker early baseline; forgetting alone cannot identify the strongest model.

The midpoint baseline quantifies the positional cue available without motion or the decoder's annotation-defined cell. Forgetting and BWT describe the shared-output trajectory under a fixed task order and retrospective validation calibration. Joint training, last-task-only fine-tuning, other task orders, and mitigation such as replay or EWC \cite{kirkpatrick2017} would help distinguish the roles of task order and shared data structure.

\subsection{Uncertainty, compute, and external validity}
Paired intervals quantify test-sequence variability only. A narrow interval excluding zero for these checkpoints does not resolve training variability; five or more seeds would give a better basis for that assessment. The IID and CL regimes also use different evaluation units and target masks. A higher CL Transformer score is not evidence that sequential training alone improves full-sequence IID generalization.

The original and early-exit profiles use fixed-size validation inputs; the Transformer window profile uses full-length validation batches. Compare times within a profiling protocol, not across workloads. Times are not batch-one or end-to-end guarantees. Estimated FLOPs do not model traffic, kernel launch, parallelism, or energy use.

The IID evaluation measures generalization to held-out CompMo sequences under the released split. A source-disjoint evaluation would address generalization to entirely unseen source motions. The stitching probe describes two local motion cues; the study does not assess captioning or a video-to-motion pipeline.

\section{Conclusion}
A fixed one-cycle exit offers the best measured latency and nearly preserves F1 relative to the tested deployable alternatives on the same multidepth-supervised backbone. Overlapping attention improves the local Transformer, particularly near the original edges, while TA-HRM retains a higher IID F1. The midpoint baseline quantifies the positional cue in the shared-output continual evaluation.

\section*{Code, data, and provenance}
\begingroup\raggedright
The \href{https://github.com/andreashirnsperger108/ta-hrm-boundary-cl-paper}{\underline{TA-HRM}} repository is on GitHub. \href{https://huggingface.co/datasets/Xusy2333/DEMO}{\underline{CompMo}} is available under the providers' terms \cite{xu2025}. Hugging Face hosts the \href{https://huggingface.co/andreashirnsperger108/ta-hrm-compmo-checkpoints}{\underline{model checkpoints}} and \href{https://huggingface.co/datasets/andreashirnsperger108/ta-hrm-compmo-predictions}{\underline{per-sequence predictions}}. See \cref{app:repro} for run and archive provenance.

The window-edge analysis is explicitly secondary and did not alter selection or calibration. OpenAI Codex assisted code development and manuscript drafting and editing. Responsibility for verifying the manuscript, code, references, and results remains with the human authors.

\endgroup
\FloatBarrier
\begingroup\raggedright

\endgroup

\clearpage
\appendix
\section{Evaluation provenance and supplementary contrasts}
\label{app:repro}
The historical protocols record split, checkpoint, calibration, and source-code fingerprints before final testing. The original results archive and checksums are documented at commit \nolinkurl{d025e57092b87c685727abd7aee7a091716fd546}; the IID and continual-learning test runs record their own code revisions. Decoder calibration searches thresholds 0.20--0.90 in 0.05 steps and distances $\{5,10,15,20,30\}$. The original ACT search also varies the halt threshold from 0.05 to 0.95 in increments of 0.05. Historical CL policies use the final-stage validation partitions and are held unchanged across the test matrix. The supplementary exit and window policies have separate validation records fixed before their test runs. Source-overlap and original window-edge analyses are post hoc and did not alter checkpoint selection.

The original profiles use 50 warm-ups and 200 synchronized passes; the matched-backbone exit profiles use 30 warm-ups and 200 passes. The window diagnostic uses 16 validation batches of four full-length inputs, two warm-up and eight measured rounds, rotating variant order within each round. The paired sequence analyses use 20,000 draws and random seed 20261207. Model training seeds are 42, 123, and 456. A reproducibility deposit should preserve checkpoint and decoder-policy hashes, per-sequence predictions, source revision, and artifact schema so that score reconstruction can be distinguished from fresh training; it should not redistribute CompMo motion arrays.

\begin{table}[!htbp]
\centering
\small
\caption{Paired F1@5 differences relative to a fixed one-cycle exit on the same backbone. Entries give the mean difference and marginal paired 95\% interval; the oracle is reoptimized within each resample.}
\label{tab:exitci}
\begin{tabular}{@{}lcc@{}}
\toprule
Policy minus Fixed 1 & IID & Final CL\\
\midrule
Fixed 2 & $-0.00187$ [$-0.00250$, $-0.00125$] & $+0.00137$ [$-0.00013$, $+0.00286$]\\
Fixed 3 & $-0.00272$ [$-0.00341$, $-0.00203$] & $+0.00112$ [$-0.00052$, $+0.00273$]\\
\actq & $+0.00015$ [$-0.00023$, $+0.00053$] & $+0.00106$ [$-0.00016$, $+0.00228$]\\
\acte & $0$ [$0$, $0$] & $0$ [$0$, $0$]\\
Confidence & $+0.00002$ [$-0.00008$, $+0.00012$] & $+0.00105$ [$-0.00058$, $+0.00266$]\\
Oracle & $+0.00632$ [$+0.00591$, $+0.00674$] & $+0.00928$ [$+0.00803$, $+0.01063$]\\
\bottomrule
\end{tabular}
\end{table}
\FloatBarrier
\end{document}